\IfFileExists{IEEEtran.cls}{\documentclass[conference]{IEEEtran}}{\documentclass[10pt,twocolumn]{article}}
\usepackage{amsmath,amssymb,amsfonts}
\usepackage{graphicx}
\usepackage{cite}
\usepackage{booktabs}
\usepackage{tabularx} 
\usepackage{array}
\usepackage{algorithm}
\usepackage{algpseudocode}
\usepackage{mathtools}
\usepackage{microtype}
\usepackage{url}
\usepackage{xcolor}
\usepackage{soul}
\usepackage{subcaption}
\definecolor{RevisionGreen}{RGB}{0,105,40}
\definecolor{RevisionRed}{RGB}{185,32,32}
\newif\iftrackchanges

\trackchangestrue

\newcommand{\Nset}{\mathcal{N}}
\newcommand{\Dset}{\mathcal{D}}
\newcommand{\Cset}{\mathcal{C}}

\title{Joint SAGIN Resource Allocation and Multi-Agent
Path Finding for Digital-Twin-Supported Remote
Robotic Applications}

\author{ \IEEEauthorblockN{ Irem Bor-Yaliniz\IEEEauthorrefmark{1}, Arman Dogru\IEEEauthorrefmark{2}, and Georges Kaddoum\IEEEauthorrefmark{3} \thanks{I. Bor-Yaliniz is a Senior Member, IEEE; A. Dogru is a Student Member, IEEE; and G. Kaddoum is a Fellow, IEEE.} } \IEEEauthorblockA{ \IEEEauthorrefmark{1}KTH Royal Institute of Technology, Sweden; \IEEEauthorrefmark{2}University of Ottawa, Canada; \IEEEauthorrefmark{3}École de technologie supérieure, Canada } }

\begin{document}
\maketitle

\begin{abstract}
Remote multi-robot missions require computation support and timely coordination despite limited terrestrial infrastructure. In this study, we develop a space--air--ground integrated network (SAGIN) framework for digital-twin-assisted multi-agent path finding. Cloud-hosted robot twins interact with environmental twins to execute PANAMA and deliver priorities and updated models for local inference via a Drone-BS and low-Earth-orbit backhaul. PANAMA priorities are mapped to bounded computation weights without altering application-level priorities. For fixed offloading and radio rates, we derive closed-form priority-aware processor allocation, latency floors, and feasibility conditions. To quantify the coordination impact of delayed information, we model receiver caches using source-time age of information (AoI) and define a directed priority-inconsistency metric restricted to PANAMA conflict events. The framework links priority generation, resource allocation, information freshness, and coordination. The results show improved Drone-BS operational lifetime through lower energy consumption and provide an estimate of the coordination cost of the resulting latency increase.
\end{abstract}


\section{Introduction}
Teams of mobile robots are increasingly considered for search and rescue, inspection, defense, and mining missions. However, the corresponding environments may lack reliable terrestrial communication and computing infrastructure. A space--air--ground integrated network (SAGIN) can provide temporary access through a low-altitude unmanned aerial vehicle equipped with a base station and an edge-computing server (thereafter referred to as the Drone-BS) and extend cloud connectivity through a low-Earth-orbit (LEO) satellite. Yet, this architecture introduces communication, propagation, and computation delays may adversely affect both task completion and freshness of the information used for robot coordination. 

Digital twins (DTs) provide a suitable execution environment for computationally demanding multi-agent coordination. In PANAMA, asymmetric observations are constructed by exposing each robot to the communicated intentions of robots within its field of view (FoV) \cite{dogru2025panama} under the assumption that these application-layer quantities are immediately available. In a remote deployment, however, PANAMA may be executed by cloud-hosted DTs, and its outputs must be delivered to the physical robots. A robot may consequently compare stale versions of its own priority and a peer's priority, which may reverse the intended yielding relation.

Although information freshness was extensively studied in communication networks, remained largely unaccounted for in this body of work. Recent satellite and integrated-network studies optimized Age of Information (AoI) or Age of Inference (AoInf) under intermittent satellite connectivity, computation offloading, and heterogeneous network resources \cite{ari2025peak,xia2023crossdomain}. Yet, these formulations generally consider abstract sensing or inference tasks and do not model how stale information changes a robot's coordination decision. Conversely, while robotics studies addressed delayed trajectory exchange, intermittent connectivity, and stale multi-robot states through bounded-delay safety checks or communication-aware data handling \cite{kondo2023robust,saboia2022achord}, these studies did not connect source-time freshness to priority-based multi-agent path finding over SAGIN. 

Previous SAGIN and digital-twin studies optimized delay, control, or resource use, but did not determine whether stale information changes coordination decisions~\cite{fang2025closedloop,mao2024multidomain}. In this study, we address this gap through the following contributions:
\begin{itemize}
\item We propose priority-aware resource allocation (PARA), which maps PANAMA priorities and computational energy costs to computation resources.Closed-form Drone-BS and cloud CPU allocations, are derived for the priority-latency oriented problem.
\item We define uplink, downlink, and end-to-end priority-ordering errors and edge-swap conflicts within the FoV and coupling it to source-time AoI. 
\end{itemize}
%
%
\section{System Model}
Let $\Nset=\{1,\ldots,N\}$ denote the robots. Robot $i$ generates a task $\mathcal{T}_i=\{s_i,c_i,\tau_i\}$, where $s_i$ is the input size, $c_i$ is the required number of CPU cycles per input bit, and $\tau_i$ is the latency requirement. The total number of required cycles is $C_i=s_ic_i$.  A binary variable $x_i$ selects Drone-BS processing when $x_i=1$ and cloud processing when $x_i=0$. The computation rates assigned to task $i$ at the Drone-BS and cloud are $f_{D,i}$ and $f_{C,i}$, respectively. 

The air-to-ground model and the positioning of the Drone-BS follows the spatial network configuration scheme in \cite{boryaliniz2019spatial}. For bandwidth $B_i^{\mathrm{G2A}}$ and transmit power $P_i$, the uplink rate is
\begin{equation}
    R_i^{\mathrm{G2A}}
    =B_i^{\mathrm{G2A}}
    \log_2\!\left(1+
    \frac{P_i10^{-L_i^{\mathrm{G2A}}/10}}
    {N_0B_i^{\mathrm{G2A}}}\right),
    \label{eq:g2a_rate}
\end{equation}
where $L_i^{\mathrm{G2A}}$ is the average ground-to-air path loss~\cite{boryaliniz2019spatial} and $N_0$ is the noise power spectral density.

The air-to-space path loss is then calculated as shown below:
\begin{equation}
    L^{\mathrm{A2S}}
    =20\log_{10}\!\left(\frac{4\pi f_{\mathrm{sat}}\bar d_{\mathrm{sat,dr}}}{c_0}\right)+\xi_{\mathrm{atm}},
\end{equation}
where $\bar d_{\mathrm{sat,dr}}$ is the average drone-BS-to-satellite distance during an association interval, $f_{\mathrm{sat}}$ is the carrier frequency and $\xi_{\mathrm{atm}}$ is atmospheric attenuation. The satellite-to-ground channel is assumed similar, except by considering $\bar d_{\mathrm{sat,gr}}$, average distance between the satellite and serving GS during service time. With bandwidth $B_i^{\mathrm{A2S}}$, Drone-BS transmit power $P_D$, and channel gain $\lVert g_i\rVert^2$, the rate is computed as follows:
\begin{equation}
    R_i^{\mathrm{A2S}}
    =B_i^{\mathrm{A2S}}
    \log_2\!\left(1+
    \frac{P_D\lVert g_i\rVert^2 10^{-L^{\mathrm{A2S}}/10}}
    {N_0B_i^{\mathrm{A2S}}}\right).
\end{equation}

The latency for Drone-BS execution is thus
\begin{equation}
    T_{i,D}
    =
    \frac{s_i}{R_i^{\mathrm{G2A}}}
    +
    \frac{C_i}{f_{D,i}} + \frac{s^{'}_i}{R_i^{\mathrm{A2G}}} .
    \label{eq:drone_latency}
\end{equation}
where $f_{D,i}$ is the Drone-AP computation capacity allocated to $\mathcal{T}_i$ in terms of CPU cycles per second, $s^{'}_i$ is the size of the response message in bits, and $R_i^{\mathrm{A2G}}$ is the air-to-ground rate expression, which is assumed to be fixed due to 3-D placement keeping the distance between the drone-BS and ground users bounded and LoS domination.
For cloud execution,
\begin{equation}
    T_{i,C}
    =
    \frac{s_i}{R_i^{\mathrm{G2A}}}
    +
    \frac{s^{'}_i}{R_i^{\mathrm{A2G}}}
    +
    \frac{s_i+s^{'}_i}{R_i^{\mathrm{A2S}}}
    +T_{\mathrm{prop}}
    +
    \frac{C_i}{f_{C,i}},
    \label{eq:cloud_latency}
\end{equation}
where $T_{\mathrm{prop}}\simeq2(\bar d_{\mathrm{sat,dr}} + \bar d_{\mathrm{sat,gr}})/c_0$. The task latency is $T_i=x_iT_{i,D}+(1-x_i)T_{i,C}$, and $f_{C,i}$ is the Cloud computation capacity allocated to $\mathcal{T}_i$ in terms of CPU cycles per second. 

Using the commonly adopted dynamic-voltage-and-frequency scaling model, the Drone-AP energy associated with task $i$ is calculated as shown below:
\begin{equation}
E_{D,i}=x_i\kappa_D f_{D,i}^2C_i+(1-x_i)P_D\frac{s_i}{R_i^{\mathrm{A2S}}},\label{eq:ener}
\end{equation}
where $\kappa_D$ is the effective switched-capacitance coefficient. Note that~\eqref{eq:ener} ignores downlink transmission from ground-to-air and receiving the message from satellite. The former part is ignored since it is common in both offloading scenarios, while the latter is omitted since the power to receive is much smaller than transmitting. Only those parameters of the system that have a prominent affect are considered for simplicity.
\begin{figure}
    \centering
    \includegraphics[width=\linewidth]{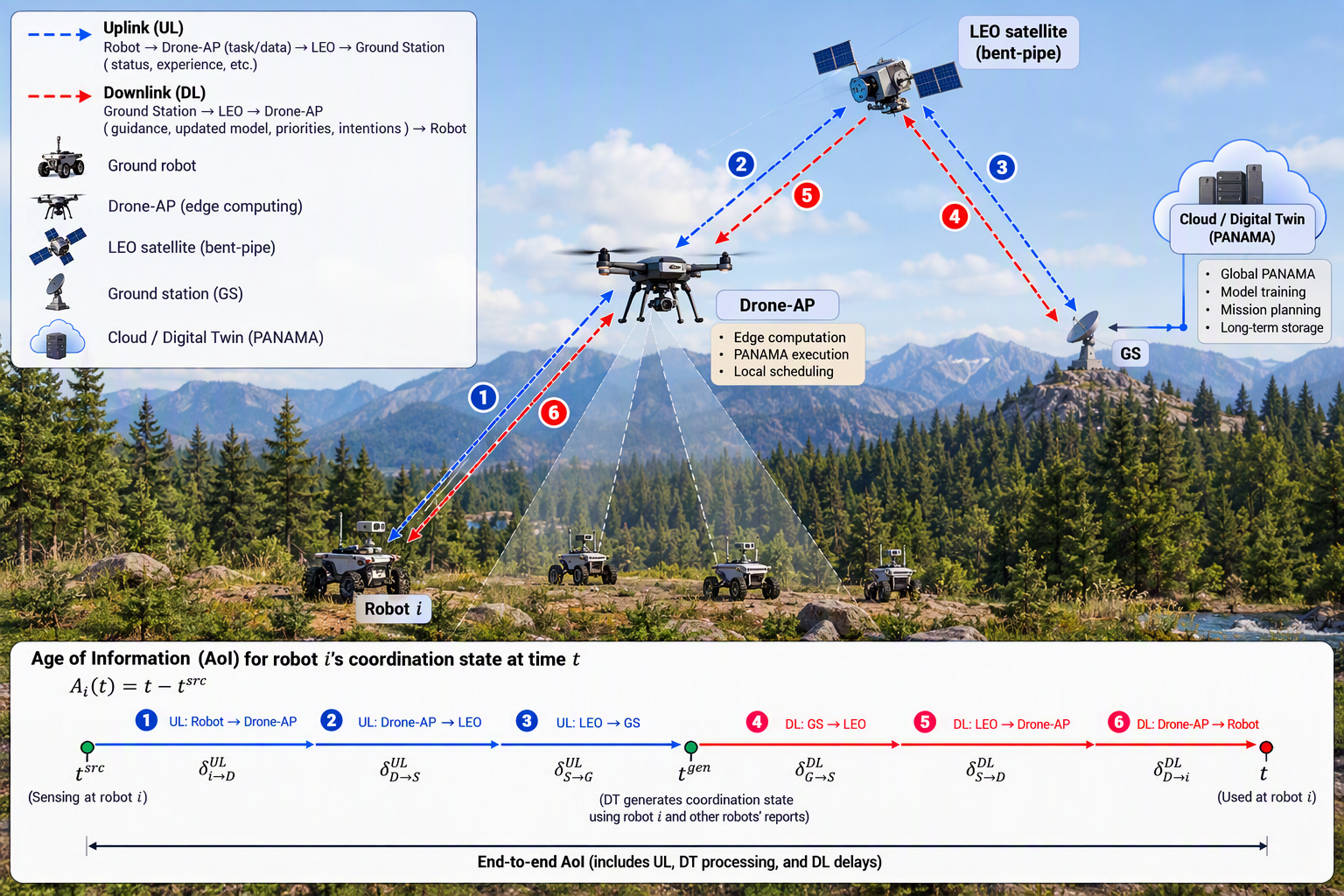}
    \caption{System model and delay definitions.}
    \label{fig:delay}
\end{figure}

\subsection{End-to-End Information Freshness} \label{subsec:end_to_end_information_freshness} 
Let $n\in\mathbb{N}_0$ index the PANAMA decision epochs, with decision
time $t_n=n\Delta$ and decision interval $\Delta>0$. PANAMA is executed
by the robot digital twins at the selected processing location. Therefore, the information delivered to a physical robot may already be
stale when the corresponding digital-twin message is generated. This
staleness originates from the robot-to-digital-twin uplink, waiting and
processing at the DT layer, and the subsequent
DT-to-robot downlink, as shown in Fig.~2.

The $k$th physical-state report of the robot $j$ is
\begin{equation}
    U_j(k)
    =
    \left(
        q_j(k),
        g_j(k),
        \mathcal{L}_j(k)
    \right),
    \label{eq:physical_state_report}
\end{equation}
where $q_j(k)$ is the sensed state for PANAMA (e.g., intentions and positions), $g_j(k)\in\{0,1\}$ is the
goal-reached flag, and $\mathcal{L}_j(k)$ contains any additional
dynamic information required by the digital twin. The report is
sampled at time $t_{j,k}^{\mathrm{sense}}$ and reaches the digital twin
at
\begin{equation}
    t_{j,k}^{\mathrm{DT-arr}}
    =
    t_{j,k}^{\mathrm{sense}}
    +
    \delta_{j,k}^{\mathrm{UL}},
    \label{eq:uplink_arrival_time}
\end{equation}
where $\delta_{j,k}^{\mathrm{UL}}$ is the corresponding end-to-end
uplink delay.

Using the physical-state reports available at decision epoch $n$, the
digital twin generates the coordination state as follows:
\begin{equation}
    S_j^{\mathrm{DT}}(n)
    =
    \left(
        I_j^{\mathrm{DT}}(n),
        \rho_j^{\mathrm{DT}}(n),
        g_j^{\mathrm{DT}}(n)
    \right),
    \label{eq:dt_coordination_state}
\end{equation}
where $I_j^{\mathrm{DT}}(n)$ is the intended path segment,
$\rho_j^{\mathrm{DT}}(n)$ is the priority generated by PANAMA from the
latest information available at the digital twin, and
$g_j^{\mathrm{DT}}(n)$ is the corresponding goal flag. A smaller
priority value indicates higher priority.

For evaluation, we define the oracle coordination state as shown below:
\begin{equation}
    S_j^{\mathrm{phys}}(n)
    =
    \left(
        I_j^{\mathrm{phys}}(n),
        \rho_j^{\mathrm{phys}}(n),
        g_j^{\mathrm{phys}}(n)
    \right),
    \label{eq:physical_coordination_state}
\end{equation}
which is the state that PANAMA would generate from the current physical
states at $t_n$. The oracle state is used only as a reference for the
end-to-end inconsistency metrics and is not assumed to be available to
the DT or the physical robots.

Each downlink message $m$ carries one coordination-state stream
$S_j^{\mathrm{DT}}$, has one receiver, and contains a payload $\psi_m$,
a generation time $t_m^{\mathrm{gen}}$, a source-information time
$t_m^{\mathrm{src}}$, and a sequence number $\nu_m$. Let
$\mathcal{D}_m$ denote the set of dynamic physical-state reports used
to generate $\psi_m$. The source-information time is then
$t_m^{\mathrm{src}}
    =
    \min_{r\in\mathcal{D}_m}
    t_r^{\mathrm{sense}}$.
Thus, $t_m^{\mathrm{src}}\leq t_m^{\mathrm{gen}}$, and
$A_m^{\mathrm{pre}}
    =
    t_m^{\mathrm{gen}}
    -
    t_m^{\mathrm{src}}$captures the age accumulated before message generation, including
uplink transmission, digital-twin waiting, and PANAMA processing. The
message arrives at robot $i$ at the following:
\begin{equation}
    t_{m,i}^{\mathrm{arr}}
    =
    t_m^{\mathrm{gen}}
    +
    \delta_{m,i}^{\mathrm{DL}},
    \label{eq:downlink_arrival_time}
\end{equation}
where $\delta_{m,i}^{\mathrm{DL}}$ is the delivery delay from the
digital-twin layer to robot $i$.
Next, let $\mathcal{M}_i^{S_j}(t)$ denote the messages carrying stream $S_j^{\mathrm{DT}}$ received by robot $i$ by time $t$. We assume a warm-started mission in which every robot receives an initial coordination state for itself and all relevant peers before the first decision.
At decision epoch $n$, robot $i$ accepts
\begin{equation}
    m_i^{S_j,*}(n)
    =
    \arg\max_{m\in\mathcal{M}_i^{S_j}(t_n)}
    \left(
        t_m^{\mathrm{gen}}.
        \nu_m
    \right)
    \label{eq:accepted_coordination_message}
\end{equation}
under lexicographic ordering. This rule prevents an older message that
arrives late from overwriting a newer accepted message. The cached
coordination state is computed as follows:
\begin{equation}
    \widehat{S}_{j\rightarrow i}(n)
    =
    \psi_{m_i^{S_j,*}(n)}
    =
    \left(
        \widehat{I}_{j\rightarrow i}(n),
        \widehat{\rho}_{j\rightarrow i}(n),
        \widehat{g}_{j\rightarrow i}(n)
    \right).
    \label{eq:cached_coordination_state}
\end{equation}
Since PANAMA is not fully executed on the physical robot, robot $i$
also receives and caches its own digital-twin coordination state
$\widehat{S}_{i\rightarrow i}(n)$.

The end-to-end AoI of the accepted coordination state becomes
\begin{equation}
    A_i^{S_j}(n)
    =
    t_n
    -
    t_{m_i^{S_j,*}(n)}^{\mathrm{src}}.
    \label{eq:end_to_end_coordination_aoi}
\end{equation}
The primary freshness measure is the end-to-end AoI in
\eqref{eq:end_to_end_coordination_aoi}, because it includes the complete physical-robot-to-digital-twin-to-robot information path.

\section{Priority-Aware Resource Allocation}
PANAMA priorities are application outputs, rather than optimization variables. Therefore, we define
\begin{equation}
    \pi_i(n)=\pi_{\min}+(\pi_{\max}-\pi_{\min})
    \frac{\rho_{\max}-\rho_i(n)}{\rho_{\max}-\rho_{\min}},
    \label{eq:priority_weight}
\end{equation}
where $0<\pi_{\min}\leq\pi_i(n)\leq\pi_{\max}$. The transformation preserves PANAMA's order, but does not modify its priorities. The ratio $\pi_{\max}/\pi_{\min}$ controls the maximum resource differentiation and prevents a low-priority task from receiving zero weight.

For one scheduling interval, let us consider
\begin{subequations}\label{prob:joint}
\begin{align}
\min_{\boldsymbol{x},\boldsymbol{f}_D,\boldsymbol{f}_C}\quad
&\sum_{i=1}^{N}\left(\omega_1\pi_iT_i+\omega_2E_{D,i}\right) \\
\mathrm{s.t.}\quad
&T_i\leq\tau_i, &&i\in\Nset,\label{eq:tau}\\
&\sum_{i=1}^{N}x_if_{D,i}\leq F_D^{\max},\\
&\sum_{i=1}^{N}(1-x_i)f_{C,i}\leq F_C^{\max},\\
&f_{D,i},f_{C,i}\geq0,\quad x_i\in\{0,1\}, &&i\in\Nset.
\end{align}
\end{subequations}
Drone-BS platform energy can be appended when a suitable model is available. The formulation of PARA in~\eqref{prob:joint} is a mixed-integer nonlinear program (MINLP).
\begin{figure*}[t!]
    \centering
    \begin{subfigure}[t]{0.49\textwidth}
        \centering
        \includegraphics[width=\linewidth, height=2cm]{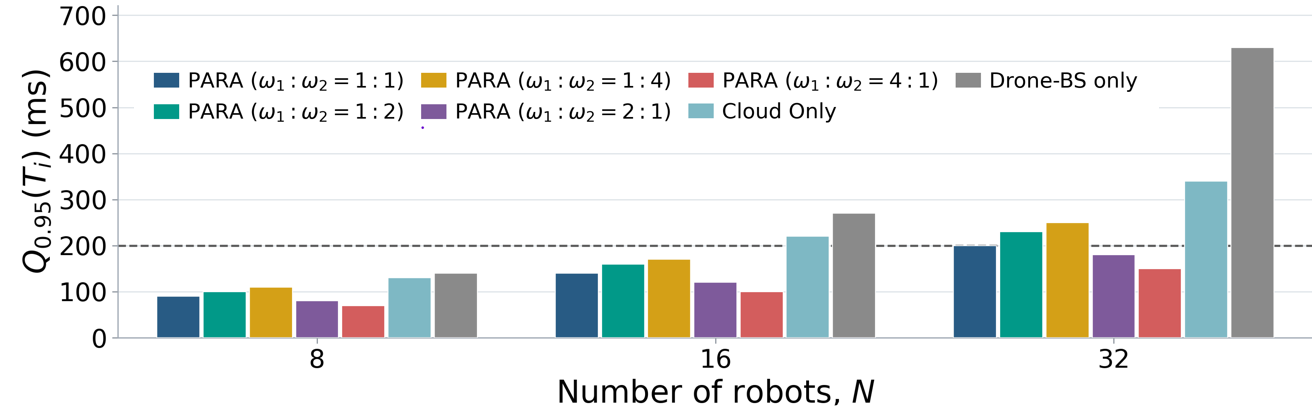}
        \caption{Average latency for successful runs.}
        \label{fig:near_crash_success_cdf}
          \end{subfigure}
        \hfill
    \begin{subfigure}[t]{0.49\textwidth}
        \centering
        \includegraphics[width=\linewidth, height=2.5cm]{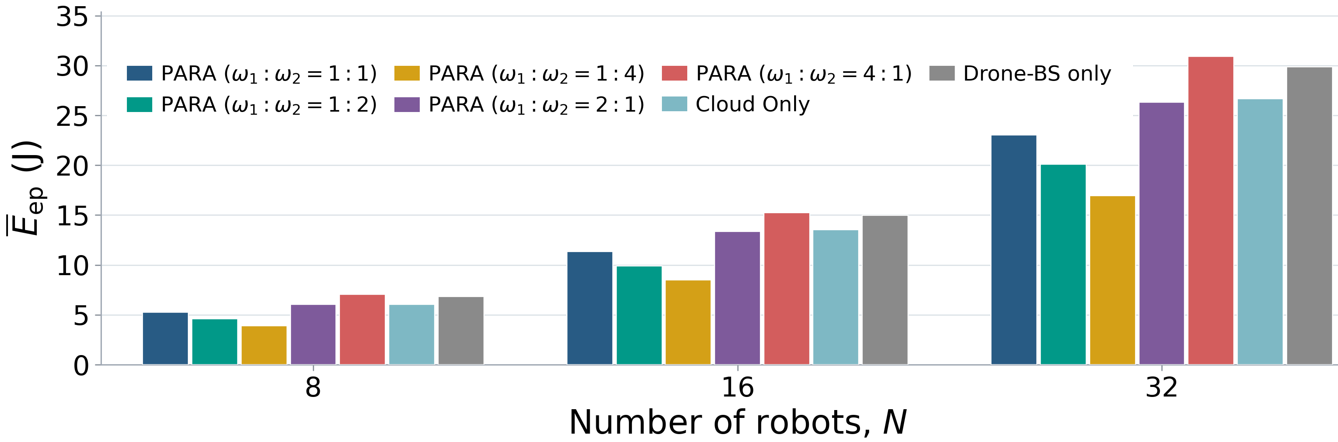}
        \caption{Average communication energy cost of the drone-BS for successful runs. }
        \label{fig:aoi_success_cdf}
    \end{subfigure}
    \caption{Average latency and energy cost for successful runs with various $\omega_1$ and $\omega_2$ combinations of~\eqref{prob:joint}.}
\label{fig:latency_energy_weights}
\end{figure*}
\begin{figure}[h!]
\includegraphics[width=\linewidth, height=2.9cm]{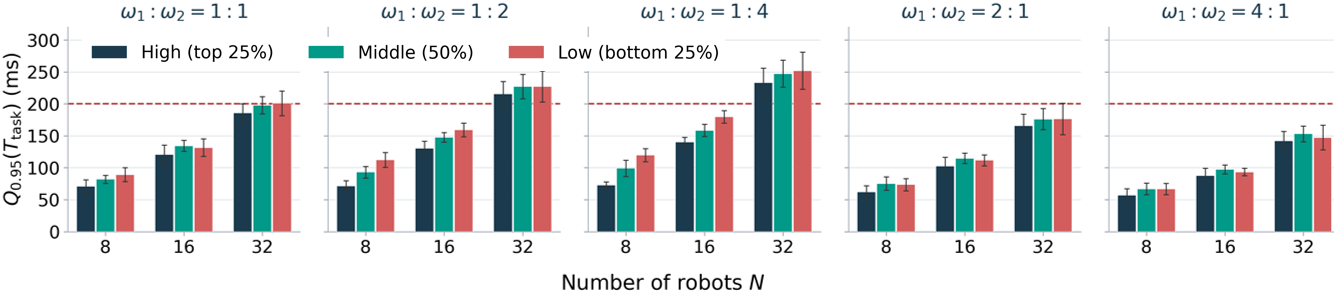}
    \caption{Average latency of robots with respect to their priorities.}
    \label{fig:priority}
\end{figure}
\subsection{Latency-Oriented Computation Allocation}
\begin{table}[t] \centering \caption{Priority-ordering and inconsistency metrics.} \label{tab:priority_inconsistency_metrics} \renewcommand{\arraystretch}{1.2} \setlength{\tabcolsep}{3pt} \begin{tabularx}{\columnwidth}{ >{\raggedright\arraybackslash}p{0.32\columnwidth} >{\centering\arraybackslash}X } \toprule \textbf{Quantity} & \textbf{Definition} \\ \midrule Current physical ordering & \( \chi_{j\prec i}^{\mathrm{phys}}(n) = \mathbf{1} \left\{ \rho_j^{\mathrm{phys}}(n) < \rho_i^{\mathrm{phys}}(n) \right\} \) \\ Digital-twin ordering & \( \chi_{j\prec i}^{\mathrm{DT}}(n) = \mathbf{1} \left\{ \rho_j^{\mathrm{DT}}(n) < \rho_i^{\mathrm{DT}}(n) \right\} \) \\ Robot-applied ordering & \( \widehat{\chi}_{j\prec i}^{(i)}(n) = \mathbf{1} \left\{ \widehat{\rho}_{j\rightarrow i}(n) < \widehat{\rho}_{i\rightarrow i}(n) \right\} \) \\ UL-induced error & \( \Xi_{j\rightarrow i}^{\mathrm{UL}}(n) = \left| \chi_{j\prec i}^{\mathrm{DT}}(n) - \chi_{j\prec i}^{\mathrm{phys}}(n) \right| \) \\ DL-induced error & \( \Xi_{j\rightarrow i}^{\mathrm{DL}}(n) = \left| \widehat{\chi}_{j\prec i}^{(i)}(n) - \chi_{j\prec i}^{\mathrm{DT}}(n) \right| \) \\ End-to-end error & \( \Xi_{j\rightarrow i}^{\mathrm{E2E}}(n) = \left| \widehat{\chi}_{j\prec i}^{(i)}(n) - \chi_{j\prec i}^{\mathrm{phys}}(n) \right| \) \\ \bottomrule \end{tabularx}\end{table}

For fixed offloading decisions and radio rates, and $\omega_2=0$, define $\Dset=\{i:x_i=1\}$ and $\Cset=\{i:x_i=0\}$. The latency-oriented Drone-BS subproblem is
\begin{equation}
    \min_{\{f_{D,i}>0\}}
    \sum_{i\in\Dset}\pi_i\frac{C_i}{f_{D,i}}
    \quad\mathrm{s.t.}\quad
    \sum_{i\in\Dset}f_{D,i}\leq F_D^{\max}.
\end{equation}
The corresponding Karush-Kuhn-Tucker (KKT) conditions give
\begin{equation}
    f_{D,i}^{*}
    =F_D^{\max}
    \frac{\sqrt{\pi_iC_i}}
    {\sum_{j\in\Dset}\sqrt{\pi_jC_j}},
    \label{eq:optimal_drone_cpu}
\end{equation}
with the following analogous cloud allocation:
\begin{equation}
    f_{C,i}^{*}
    =F_C^{\max}
    \frac{\sqrt{\pi_iC_i}}
    {\sum_{j\in\Cset}\sqrt{\pi_jC_j}}.
\end{equation}
The resulting Drone-BS latency is then
\begin{equation}
    T_{i,D}^{*}
    =d_{i,D}+\frac{C_i}{F_D^{\max}}
    +\frac{\sqrt{C_i}}{F_D^{\max}\sqrt{\pi_i}}
    \sum_{\substack{j\in\Dset\\j\neq i}}\sqrt{\pi_jC_j},
    \label{eq:priority_delay}
\end{equation}
where $d_{i,D}=s_i/R_i^{\mathrm{G2A}}+{s^{'}_i}/R_i^{\mathrm{A2G}}$. Holding competing weights fixed, $\partial T_{i,D}^{*}/\partial\pi_i\leq0$. The minimum attainable latency under fixed rate and offloading is
\begin{equation}
    \lim_{\pi_i\rightarrow\infty}T_{i,D}^{*}
    =d_{i,D}+\frac{C_i}{F_D^{\max}}.
\end{equation}
The bounded mapping in \eqref{eq:priority_weight} excludes the starvation limit $\pi_i\rightarrow0$. For a fixed Drone-BS task set, all deadlines are feasible if and only if
\begin{equation}
    \tau_i>d_{i,D},\quad i\in\Dset,
    \qquad
    \sum_{i\in\Dset}\frac{C_i}{\tau_i-d_{i,D}}\leq F_D^{\max}.
    \label{eq:deadline_feasibility}
\end{equation}
The same result holds for the cloud after replacing $d_{i,D}$ and $F_D^{\max}$ with $d_{i,C}=s_i/R_i^{\mathrm{G2A}}+(s_i+s^{'}_i)/R_i^{\mathrm{A2S}}+T_{\mathrm{prop}}+{s^{'}_i}/R_i^{\mathrm{A2G}}$ and $F_C^{\max}$.  \eqref{eq:optimal_drone_cpu}-\eqref{eq:deadline_feasibility} characterize latency-oriented computation sharing. Problem~\eqref{prob:joint} includes the Drone-BS dynamic-computation energy, which depends on the assigned CPU rate and is solved numerically in the joint MINLP.

\section{Delayed PANAMA Coordination}
\subsection{End-to-End Priority Inconsistency}
\label{subsec:end_to_end_priority_inconsistency}
Communication delay can affect the PANAMA ordering at two stages.
First, delayed physical-state reports may cause the digital twin to
calculate priorities from stale robot states. Second, delayed delivery
of the resulting coordination states may cause a physical robot to
apply an outdated digital-twin ordering. The required ordering and
error definitions are summarized in
Table~\ref{tab:priority_inconsistency_metrics}, where all ordering-error variables are binary.

The physical reference ordering is calculated from the oracle
priorities in~\eqref{eq:physical_coordination_state}; the digital-twin
ordering is calculated from the priorities in
\eqref{eq:dt_coordination_state}, and finally, the robot-applied ordering is
calculated from the cached priorities in
\eqref{eq:cached_coordination_state}. In particular, the ordering
applied by robot $i$ compares
$\widehat{\rho}_{j\rightarrow i}(n)$ with
$\widehat{\rho}_{i\rightarrow i}(n)$. Both values are cached because robots only perform local inference with the data they have, which includes the PANAMA priorities determined by the DTs. 


To restrict the metric to coordination-relevant interactions, let
$\zeta_{j\rightarrow i}(n)\in\{0,1\}$ indicate whether the cached
intentions $\widehat{I}_{i\rightarrow i}(n)$ and
$\widehat{I}_{j\rightarrow i}(n)$ predict a vertex conflict or an
edge-swap conflict within robot $i$'s square FoV over the considered
intention horizon. The corresponding FoV-relevant end-to-end
inconsistency is computed as follows:
\begin{equation}
    \widetilde{\Xi}_{j\rightarrow i}^{\mathrm{E2E}}(n)
    =
    \zeta_{j\rightarrow i}(n)
    \Xi_{j\rightarrow i}^{\mathrm{E2E}}(n).
    \label{eq:fov_e2e_inconsistency}
\end{equation}

The AoI-weighted metric is then
\begin{equation}
    \widetilde{\Xi}_{j\rightarrow i}^{A,\mathrm{E2E}}(n)
    =
    \widetilde{\Xi}_{j\rightarrow i}^{\mathrm{E2E}}(n)
    \frac{
        \max
        \left\{
            A_i^{S_j}(n),
            A_i^{S_i}(n)
        \right\}
    }{\Delta},
    \label{eq:aoi_weighted_e2e_inconsistency}
\end{equation}
where $\Delta$ is the robots' decision deadline. Therefore, when a coordination-relevant end-to-end ordering error occurs,
\eqref{eq:aoi_weighted_e2e_inconsistency} expresses the age of the
older cached self or peer coordination state in units of PANAMA decision intervals~\cite{dogru2025panama}. Note that $\Delta$ and $\tau$ are not necessarily the same.

\section{Simulations and Results}
All simulation parameters can be found in~\cite{nodal2026sagin}. A ``successful" experiment is when all robots reach their goals; all other experiments where either at least one robot could not reach its goal or where the scenario was infeasible due to communication and computation limitations are considered ``unsuccessful". Always full buffer is assumed. We first show the effectiveness of PARA, and~\eqref{prob:joint} in Fig.~\ref{fig:latency_energy_weights}. The results reveal that, for increasing $N$, energy-centric approach (yellow) can improve cost, while keeping the operation feasible since the delay is below $\Delta$. Also, Fig.~\ref{fig:priority} dissects the average metric wrt. the priority of the robots. Across all scenarios, priority of the robot is consistent with the average delay.

\begin{figure}
    \centering
\includegraphics[width=\linewidth, height=3.8cm]{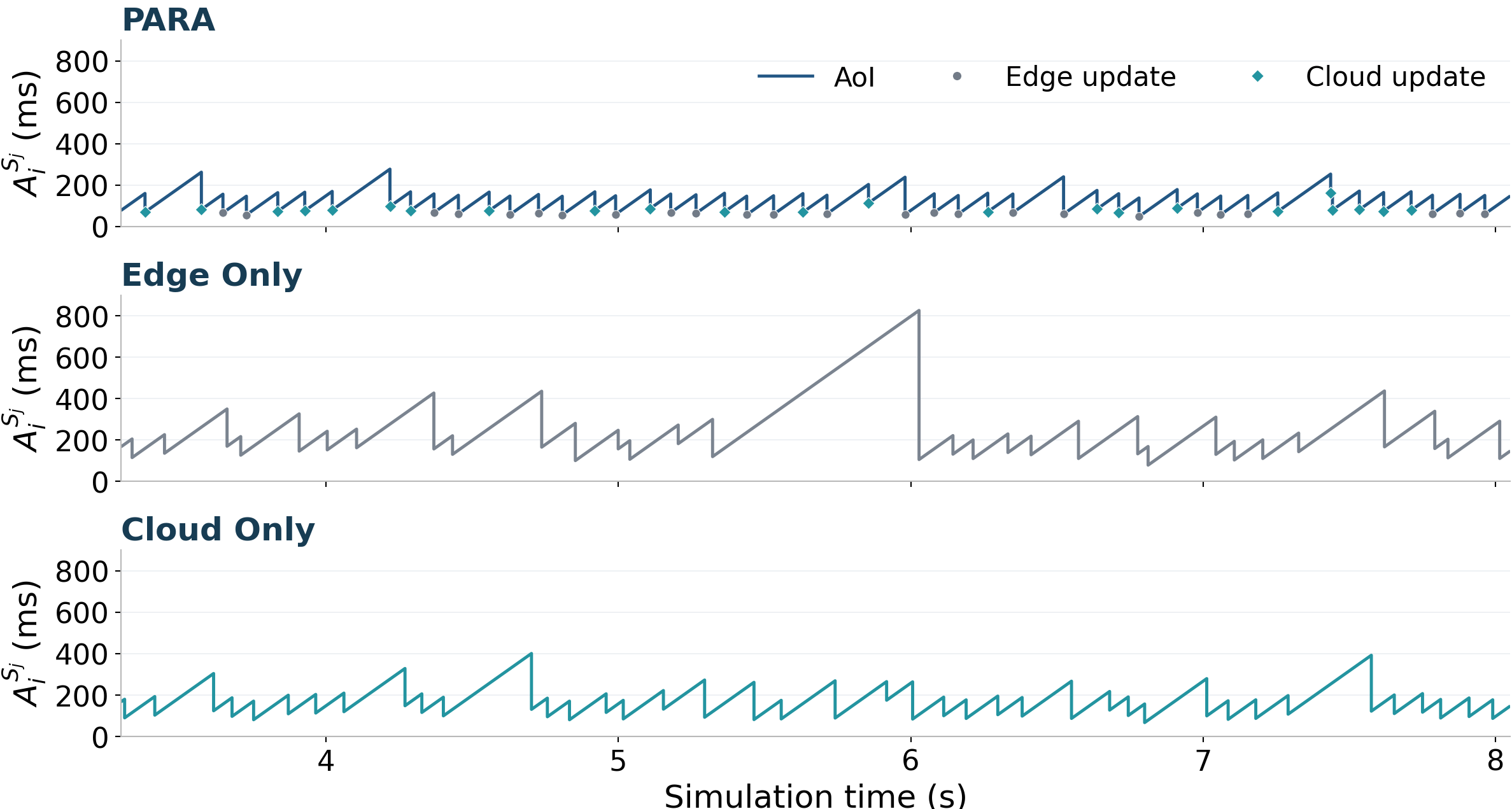}
    \caption{Example of AoI of a robot based on \eqref{eq:end_to_end_coordination_aoi} for a 16-robot scenario with $\Delta = 200$ ms.}
    \label{fig:aoi}
\end{figure}

Fig.~\ref{fig:aoi} exemplifies the AoI of a robot and shows that PARA uses the Drone-BS for freshness when beneficial, while using the cloud to prevent local processing congestion. This can cause significant staleness, as shown in the edge only scenario in the middle. 
  
\begin{figure*}
    \centering
    \begin{subfigure}[t]{0.3\textwidth}
        \centering
        \includegraphics[width=\linewidth]{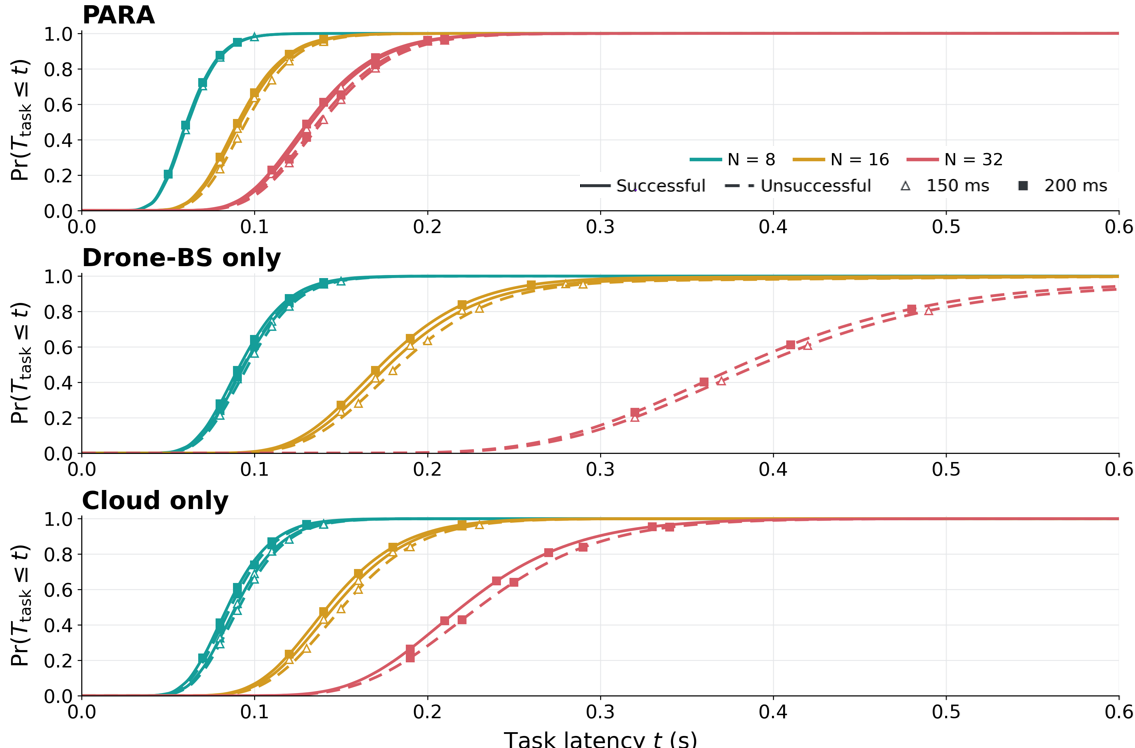}
        \caption{Task latency.}
        \label{fig:near_crash_success_cdf}
          \end{subfigure}
        \hfill
    \begin{subfigure}[t]{0.3\textwidth}
        \centering
        \includegraphics[width=\linewidth]{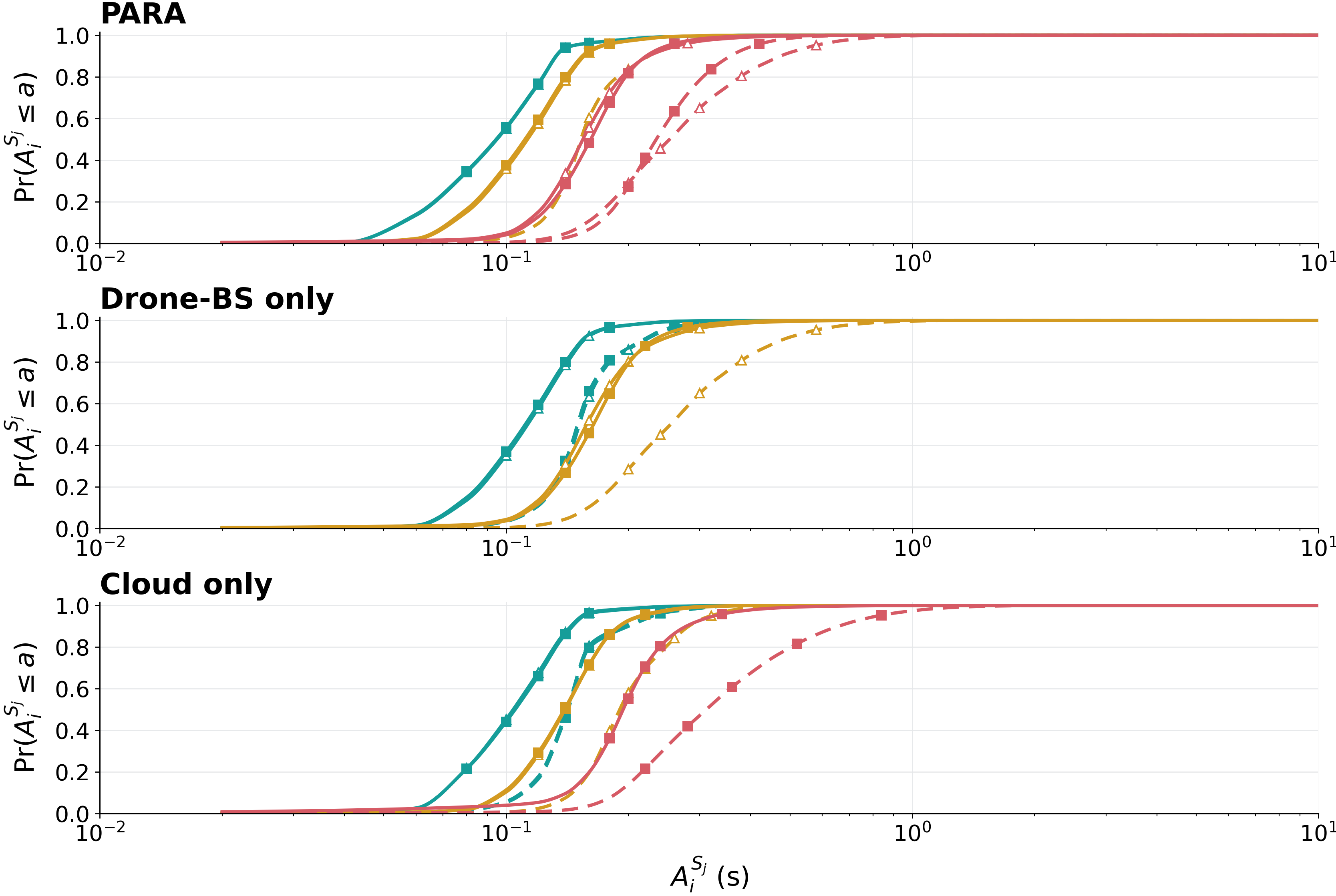}
        \caption{End-to-end AoI.}
        \label{fig:aoi_success_cdf}
    \end{subfigure}
    \hfill
    \begin{subfigure}[t]{0.3\textwidth}
        \centering
        \includegraphics[width=\linewidth]{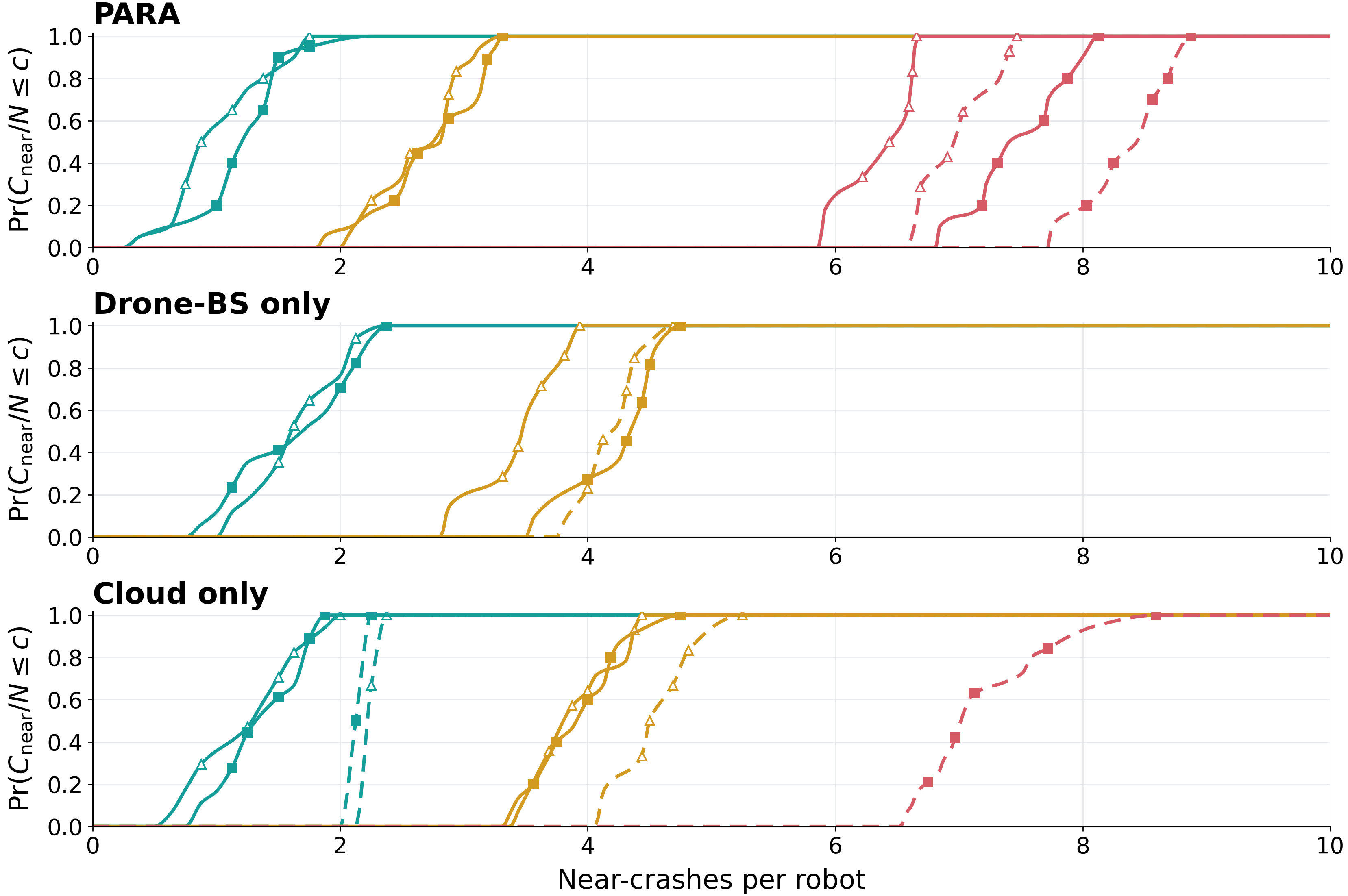}
        \caption{Near-crashes per robot.}
        \label{fig:near_crash_success_cdf}
    \end{subfigure}
    \caption{CDF of latency, decision-time information freshness~\eqref{eq:end_to_end_coordination_aoi} and
    crash risk for successful and unsuccessful
    missions under $\Delta$ of \(150\) and \(200\) ms.}
    \label{fig:cdfs}
\end{figure*}
\begin{figure*}[h!]
    \centering
    \includegraphics[width=0.9\linewidth, height=3cm]{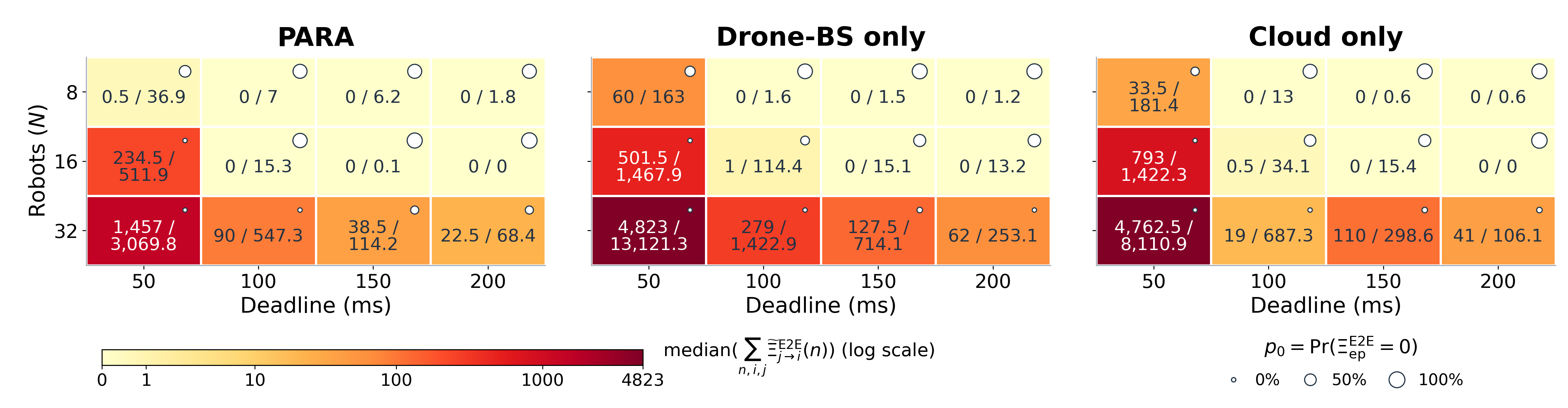}
    \caption{End-to-end ordering error ($\Xi_{j\rightarrow i}^{\mathrm{E2E}}(n)$).}
    \label{fig:heatmap}
\end{figure*}
Fig.~\ref{fig:cdfs} shows that, in the same decision-waiting budget, PARA substantially reduces the fraction of delayed information that develops into conflict-relevant priority inconsistency. Increasing $N$ shifts the latency and AoI distributions to the right due to a greater resource contention, whereas PARA maintains the lowest latency and freshest information through priority-aware resource allocation. The near-crash CDFs do not follow latency directly, as increasing $\Delta$ can allow newly delivered priorities to replace cached ones. Therefore, safe coordination requires both rapid information delivery and sufficient opportunity to incorporate fresh information into the decision. Furthermore, PARA extends the feasibility region, where drone-BS only and cloud-only systems fail with increasing $N$. 

Fig.~\ref{fig:heatmap} distinguishes stale information from stale information that changes a priority relation associated with a predicted FoV conflict. Under the same robot population and $\Delta$, adaptive placement substantially reduces the semantic-error burden relative to both fixed architectures. For instance, at \(N=32\) and \(\Delta=50\) ms, the median cumulative error count is approximately \(1457\) under adaptive placement, as compared to \(4823\) and \(4762.5\) under Drone-BS-only and cloud-only processing, respectively. Therefore, the adaptive policy reduces the cumulative burden by approximately \(70\%\), indicating that processing placement affects not only AoI, but also the likelihood that stale information becomes relevant to PANAMA's yielding decision. Several configurations have a zero median but a nonzero 90$^{\text{th}}$ percentile, showing that typical operations can remain error-free while a minority of missions experience substantial priority inconsistency. Normalized FoV-relevant error rates are reported to distinguish increased semantic risk from the larger number of interaction opportunities.

\section{Conclusions and Future Work}
In this paper, we developed a cross-layer SAGIN framework for remote robots whose DTs execute PANAMA in the cloud. An information-freshness model linked DT states, robot caches, source-time AoI, and FoV-relevant priority inconsistencies, revealing when delayed information can alter coordination decisions. The results revealed a responsiveness--freshness trade-off: shorter waiting enables faster action but risks stale coordination information, whereas moderate waiting improves decision freshness. Note that PARA is heuristically solved with the interior-point optimizer of CVX. Future work should analyze the joint problem and optimality gaps, integrate priority- and AoI-aware scheduling, handle DT synchronization issues, and investigate stochastic-priority extensions of PANAMA.
\bibliographystyle{IEEEtran}
\bibliography{references.bib}
\end{document}